\documentclass[a4paper,fleqn]{cas-sc}

\usepackage[authoryear,sort]{natbib}
\usepackage{setspace}
\usepackage{lmodern}
\usepackage{tabularx}
\usepackage{needspace}
\usepackage{algorithm}
\usepackage{algpseudocode}
\usepackage{placeins}
\usepackage{flafter}
\usepackage[capitalise,noabbrev]{cleveref}
\graphicspath{{figures/}}

\newcommand{\Rcal}{\mathcal{R}}
\newcommand{\AblB}{0.896}
\newcommand{\AblBCost}{0.016}
\newcommand{\AblH}{0.367}
\newcommand{\AblNone}{0.912}
\newcommand{\BEBottleneck}{2.36}
\newcommand{\BECoupled}{1.59}

\newcommand{\BEParallel}{1.52}

\newcommand{\BetterDtDemo}{70\%}

\newcommand{\CIBottleneckDT}{$[+0.004, +0.010]$}

\newcommand{\CICoupledDT}{$[+0.003, +0.010]$}
\newcommand{\CICoupledParallel}{$[-0.008, -0.002]$}

\newcommand{\CIParallelDT}{$[+0.008, +0.014]$}

\newcommand{\CorrBottleneckOracle}{$+0.005$}
\newcommand{\CorrBottleneckPf}{$-0.010$}

\newcommand{\CorrCoupledOracle}{$+0.012$}
\newcommand{\CorrCoupledPf}{$+0.009$}
\newcommand{\CorrPBottleneckOracle}{$p = 0.081$}
\newcommand{\CorrPBottleneckPf}{$p = 0.007$}

\newcommand{\CorrPCoupledOracle}{$p < 0.001$}
\newcommand{\CorrPCoupledPf}{$p = 0.002$}

\newcommand{\DataRCREpsZero}{0.850}

\newcommand{\DiffBottleneckDT}{$+0.007$}

\newcommand{\DiffCoupledDT}{$+0.007$}
\newcommand{\DiffCoupledParallel}{$-0.005$}

\newcommand{\DiffParallelDT}{$+0.011$}

\newcommand{\EpochsSelected}{10--70}
\newcommand{\EpochsSelectedKOne}{50--80}
\newcommand{\ExpActionCorr}{0.52--0.54}
\newcommand{\ExpActionSign}{72\%}
\newcommand{\ExpBeliefCorr}{0.85}

\newcommand{\ExpBottleneckBelief}{8.2}

\newcommand{\ExpCoupledBelief}{7.7}

\newcommand{\ExpParallelBelief}{7.4}

\newcommand{\ExpParallelBeliefP}{$p = 0.196$}
\newcommand{\ExpParallelBetter}{87\%}

\newcommand{\ExpParallelRCR}{0.768}
\newcommand{\ExpParallelTopDiff}{$+0.028$}
\newcommand{\ExpParallelTopP}{$p = 0.085$}

\newcommand{\NPlayers}{172}

\newcommand{\PCoupledParallel}{$p = 0.001$}
\newcommand{\PFErrData}{1.23}

\newcommand{\PFShareOfOracle}{73\%}
\newcommand{\PParallelDT}{$p < 0.001$}
\newcommand{\PlayerBelief}{7.0}
\newcommand{\PlayerBeliefRCRCorr}{$-$0.79}
\newcommand{\PlayerRCR}{0.492}

\newcommand{\RCRShiftParallel}{0.891}

\newcommand{\ShiftDiffParallelDT}{$+0.017$}

\newcommand{\ShiftPParallelDT}{$p < 0.001$}
\newcommand{\SumSDBottleneck}{1.32}

\begin{document}
\let\WriteBookmarks\relax

\renewcommand{\topfraction}{0.9}
\renewcommand{\bottomfraction}{0.85}
\renewcommand{\textfraction}{0.08}
\renewcommand{\floatpagefraction}{0.65}
\setcounter{topnumber}{3}
\setcounter{bottomnumber}{2}
\setcounter{totalnumber}{5}
\makeatletter
\setlength{\@fptop}{0pt}
\setlength{\@fpsep}{12pt}
\setlength{\@fpbot}{0pt plus 1fil}
\makeatother

\shorttitle{Belief-aware Decision Transformers for geosteering}
\shortauthors{H.E. Djecta et al.}

\title[mode=title]{Belief-Aware Decision Transformers for Geosteering: Sequence Modeling under Geological
Uncertainty and Offline-to-Online Adaptation}

\author[1,2]{Hibat Errahmen Djecta}[orcid=0009-0005-9417-8364]
\cormark[1]
\ead{hidj@norceresearch.no}
\affiliation[1]{organization={NORCE Research AS},
            addressline={P.O. Box 22 Nygårdstangen},
            postcode={5838},
            city={Bergen},
            country={Norway}}
\affiliation[2]{organization={University of Stavanger},
            addressline={P.O. Box 8600},
            postcode={4036},
            city={Stavanger},
            country={Norway}}

\author[1]{Sergey Alyaev}
\author[1]{Kristian Fossum}
\author[2]{Reidar B. Bratvold}
\author[2]{Dan Sui}

\cortext[1]{Corresponding author}

\begin{abstract}
Some decisions cannot wait for complete information, and their consequences cannot be undone. Drilling a well through uncertain geology is one such challenge: each steering action fixes part of the path while the surrounding rock layers are still being inferred from noisy measurements. We evaluate Decision Transformers trained on simulated trajectories generated by a reinforcement-learning agent coupled with a particle filter. Each policy drills unseen simulated wells in closed loop. The standard Decision Transformer achieves greater reservoir contact than its demonstrator, and predicting reservoir-boundary distances as an auxiliary task further improves steering. A context-length evaluation shows that using the full drilling history does not necessarily improve outcomes, supporting model selection based on executed trajectories. We compare architectures that predict boundary distances, use them alongside latent features, or restrict steering to those distances alone. The distance-only model produces less accurate physical estimates and does not reliably benefit from correction. Under degraded sensor conditions, particle-filter updates to estimates used alongside latent features improve steering without policy retraining. Using base distance and layer dip, together with training that exposes the action head to corrected estimates, also makes the strict bottleneck responsive to accurate correction. In a simulator analog of a competition well, the policies achieve reservoir-contact outcomes comparable to the top quarter of human participants. The geoscientific insight is that improved reservoir-boundary estimates do not automatically improve reservoir contact: their value depends on the geological representation and how the steering policy uses updated information. Validation across geological settings and field conditions remains necessary.
\end{abstract}

\begin{highlights}
\item A 20-step context yields the highest reservoir contact in the context evaluation
\item Auxiliary prediction of reservoir-boundary distances improves steering performance
\item A distance-only belief bottleneck can lose physical accuracy and resist correction
\item Particle-filter belief correction improves steering without policy retraining
\item Policies achieve reservoir contact comparable to top-quartile players in simulation
\end{highlights}


\maketitle
\doublespacing

\section{Introduction}
\label{sec:introduction}
Autonomous systems must often act before uncertainty about their surroundings is resolved. A self-driving vehicle navigating an occluded road and an autonomous underwater vehicle operating with limited visibility both depend on estimates built from incomplete sensor observations. As new information arrives, the system must translate its revised understanding into useful actions. For a learned policy, this requires a way to incorporate updated environmental estimates without retraining the policy during deployment. This requirement is particularly consequential in geosteering, where each action leaves a permanent drilled path. The well must remain within a target reservoir layer whose boundaries are inferred from noisy, indirect logging-while-drilling (LWD) measurements. Faults and changing dip can make an earlier interpretation inadequate, yet drilling decisions must continue before the geology ahead is fully known. Maintaining reservoir contact therefore requires a policy that can use measurement history and respond to revised geological information.

This coupling between interpretation and action motivates decision-theoretic geosteering, which evaluates steering alternatives in light of uncertain geology and future information~(\citealp{kullawan2014}, \citeyear{kullawan2018}). Computational workflows can update geological estimates and use them to guide planning or a learned policy. Our earlier dual-network deep reinforcement learning (DRL) agent, for example, uses a particle filter (PF) to provide geological information for steering~\citep{djecta2025iccs}. Its simulated trajectories also provide demonstrations from which another policy can learn, allowing the experience collected by the demonstrator to be reused. A Decision Transformer (DT) learns such a policy from sequences of observations, actions and returns~\citep{chen2021dt}. For geosteering, this provides a way to use measurement history without collecting new simulator interactions during policy training. Our initial DT study established this approach using DRL+PF demonstrations~\citep{djecta2025neurips}. However, a history-dependent steering policy need not expose its geological interpretation: information relevant to the next action can remain embedded in latent features. This limits the ability to inspect its boundary estimates or incorporate an external correction through a defined physical interface.

Predicting distances from the bit to the reservoir boundaries offers such an interface, but raises a further question. An estimate that helps train a policy is not necessarily one that the policy uses as a physical quantity. Accurate steering can coexist with inaccurate boundary predictions, and replacing those predictions with more accurate values need not improve the resulting actions. The relationship between prediction, action and correction must therefore be evaluated through the trajectories the policy actually drills.

We investigate this relationship by comparing a standard DT with three variants that predict boundary distances: Parallel, Coupled and Strict Bottleneck. These respectively use boundary prediction as an auxiliary task, provide predictions alongside latent features to the action head, or restrict that head to the predictions alone. We examine whether physical supervision improves steering, how direct dependence on these estimates affects their accuracy, and when PF-based corrections improve decisions under degraded sensor conditions without policy retraining. Context-length experiments and additional tests of training targets and belief representations clarify the conditions under which these mechanisms work. Evaluation uses held-out simulated wells and a simulator analog of a Geosteering World Cup well, with human trajectories reserved for comparison. This article builds on our NeurIPS sequence-policy study~\citep{djecta2025neurips} and the architectures introduced in our ICML belief-aware workshop paper~\citep{djecta2026belief}. Beyond these initial formulations, this study develops the methodology through alternative belief supervision, a revised representation of geological state, and correction-aware training. PF estimates provide an alternative to ground-truth belief targets, while a base-distance-and-dip representation changes the geological information supplied to the action predictor. Correction-aware training exposes the policy to belief replacement during learning, explicitly addressing how external geological updates influence steering decisions. The geoscientific contribution is to distinguish accurate geological interpretation from useful steering information: in the tested geological setting, improving reservoir-boundary estimates alone does not ensure greater reservoir contact. By comparing boundary-distance and base-distance-and-dip representations under degraded measurements and external corrections, we examine which geological quantities and update mechanisms support steering decisions. This connects the computational design to the geoscientific question of how revised subsurface interpretations should inform decisions under geological uncertainty.

The remainder of the paper is organized as follows. Section~\ref{sec:related} reviews related work and distinguishes this article from our previous publications. Section~\ref{sec:problem} formulates the geosteering problem and describes the demonstration dataset. Section~\ref{sec:baseline} introduces the DT baseline, and Section~\ref{sec:belief} presents the belief-aware architectures and online correction mechanism. Section~\ref{sec:experiments} describes the evaluation protocol and reports steering, belief-prediction and correction results, including the human comparison. Section~\ref{sec:discussion} discusses the findings and limitations, and Section~\ref{sec:conclusions} concludes. The appendices provide notation (\cref{tab:nomenclature}), training algorithms and supporting experiments.

\section{Related Work}
\label{sec:related}
The distinction between estimating geology and choosing a steering action provides a useful starting point for positioning this study. Decision-theoretic geosteering considers how uncertainty and future observations affect the value of a trajectory~(\citealp{kullawan2014}, \citeyear{kullawan2018}). Ensemble data assimilation~\citep{evensen2003} supports this process by updating geological realizations, which can then inform decision optimization~\citep{alyaev2019}. Our DISTINGUISH workflow combines generative geology, ensemble updating and dynamic programming~\citep{alyaev2024distinguish}; its expanded preprint develops probabilistic look-ahead support~\citep{alyaev2026generative}. Related web and sandbox systems make ensemble workflows interactive~\citep{alyaev2026webdemo,alyaev2026sandbox}. Together, these approaches motivate retaining an explicit connection between geological interpretation and steering. Here, we examine that connection within a policy learned from trajectories, using compact boundary estimates as the interface.

The quality of this interface depends partly on what can be inferred from the measurements. Multi-modal log inversion~\citep{alyaev2022inversion} and neural proxies for variational Bayesian inversion~\citep{fossum2026jacobians} address measurement interpretation, whereas diffusion geomodeling generates plausible ahead-of-bit realizations~\citep{saleem2026diffusion}. Our Geology Forecast Challenge study evaluates probabilistic boundary prediction from interpreted lateral stratigraphies~\citep{djecta2026forecast}. A related workshop presentation connects progressive generative geomodeling and ensemble filtering with learned and algorithmic steering~\citep{alyaev2026progressive}. These studies address complementary parts of the estimation problem. Our focus is the subsequent decision: whether an estimated physical quantity improves steering, and whether improving that quantity during deployment improves the action selected from it.

Reinforcement learning (RL) offers a way to learn the action-selection mechanism itself. Deep Q-Network geosteering~\citep{muhammad2025rl}, RL with particle filtering~\citep{muhammad2024pf}, and comparisons with human experts~\citep{muhammad2025robot} establish this direction. Our dual-network DRL+PF agent~\citep{djecta2025iccs} supplies the demonstrations used here. The expanded framework compares approximate dynamic programming, DRL and Dual DRL under a common PF representation, including trajectory smoothness and industrial-simulator verification~\citep{djecta2026decision}. We build on the experience generated by that demonstrator, learning from a fixed trajectory dataset rather than collecting new simulator interactions during policy training. This distinction concerns training; both approaches can deploy trained policies without exploratory drilling.

Sequence modeling makes those recorded histories available to the learned policy. Decision Transformers~\citep{chen2021dt} and Trajectory Transformers~\citep{janner2021tt} formulate decision learning through conditional sequences, providing a basis for using observations whose significance depends on earlier measurements and actions. In geological carbon storage, a Geophysical DT has been reported for injection control~\citep{noh2026dt}, followed by offline--online training using seismic and borehole-gravity observations~\citep{noh2026gdt}. Our deployment mechanism differs: network parameters remain fixed, and online updates replace selected boundary estimates. The question is therefore how to construct a representation through which new geological information can influence an already trained policy.

This representation question also connects the study to world models~\citep{ha2018worldmodels}, Bayesian filtering~\citep{kaelbling1998}, variational belief learning~\citep{igl2018dvrl} and belief--policy imitation~\citep{gangwani2019bmil}. More recent approaches include next-latent prediction in transformer training~\citep{teoh2025nextlat} and policy-conditioned latent dynamics learned from offline, reward-free transitions~\citep{bagatella2025tdjepa}. These works motivate learning representations that support decisions under hidden-state information. We supervise named physical quantities and test their replacement directly, distinguishing their value as auxiliary training targets from their value as inputs that remain meaningful when corrected.

Our NeurIPS workshop paper established DT geosteering from DRL+PF trajectories and the effect of temporal context~\citep{djecta2025neurips}; it provides the sequence-policy baseline extended here to an explicit physical estimate within the policy.

The closest methodological predecessor is our ICML workshop paper~\citep{djecta2026belief}, which introduced the shared encoder, belief and action outputs, the four model configurations, and controlled replacement of predicted beliefs. Those architectural choices and the replacement mechanism are retained here and attributed to that work. The journal contribution is the extended investigation of how the learned physical representation supports steering: whether the action head uses it, whether it can be learned without geological ground truth, and which representation and training choices make later correction effective.

These questions are addressed by the action-input ablation (Appendix~\ref{sec:exp-ablation}), training against PF estimates (Appendix~\ref{sec:exp-pfbelief}), and the base-and-dip representation with correction-aware training (Appendix~\ref{sec:exp-remedies}), alongside the joint analysis of steering, boundary-prediction error and correction (Sections~\ref{sec:exp-variants}--\ref{sec:exp-correction}).

Finally, evaluating a steering policy requires a comparison of executed decisions as well as prediction errors. The interactive geosteering benchmark~\citep{alyaev2021benchmark}, subsequent human-decision analysis~\citep{cheraghi2025gwc}, and released competition data~\citep{alyaev2025gwcdata} provide a basis for such a comparison. We reserve the human trajectories for evaluation in a simulator analog of the competition well. This complements the synthetic-well experiments with a common geological case, while preserving the distinction between comparable reservoir contact under the stated protocol and operational equivalence with field experts.

\section{Problem Formulation and Data Generation}
\label{sec:problem}
\subsection{Geosteering as a partially observable decision problem}
\label{sec:pomdp}
Simulator distances retain feet to match the implementation. Throughout this article, $1$~ft $=0.3048$~m and $1$~ft$^2=0.09290304$~m$^2$: multiply distance errors and standard deviations by 0.3048 to obtain meters, and action mean squared error (MSE) by 0.09290304 to obtain m$^2$.

Geosteering is formulated as a partially observable Markov decision process (POMDP) in the two-dimensional simulator of~\citet{djecta2025iccs}. Each step advances 50~ft (15.24~m) horizontally; $t$ is therefore a spatial index. The hidden state $s_t$ comprises bit position, inclination, and reservoir-boundary positions. The observation $o_t$ contains gamma-ray (GR) samples every 2~ft (0.6096~m) over the preceding 50~ft, inclination, and depth relative to the starting depth. The action $a_t$, in the admissible action set $\mathcal{A}$, is
\begin{equation}
a_t = (\Delta z_{1,t}, \Delta z_{2,t}) \in \mathcal{A},
\label{eq:action}
\end{equation}
where $\Delta z_{1,t}$ is measured below the bit at a point 25~ft (7.62~m) ahead, and $\Delta z_{2,t}$ below that point a further 25~ft (7.62~m) ahead, subject to
\begin{equation}
\lVert a_t \rVert_\infty \leq \delta_{\max},
\label{eq:constraint}
\end{equation}
Here $\lVert a_t\rVert_\infty=\max(|\Delta z_{1,t}|,|\Delta z_{2,t}|)$ bounds both offsets by $\delta_{\max}=4$~ft (1.2192~m). The executed curve has minimum radius $r_{\min}=152$~ft (46.3296~m). This limits dogleg severity, the change in well direction per unit drilled length, reflecting tool and drill-string curvature constraints. These steering constraints limit recovery after an irreversible exit.

The scalar GR reading $y_t$ at bit position $x_t$ follows
\begin{equation}
y_t = f(x_t) + \epsilon_t, \qquad \epsilon_t \sim \mathcal{N}(0, \sigma^2),
\label{eq:obs}
\end{equation}
where $\epsilon_t$ is measurement noise and $\mathcal{N}(0,\sigma^2)$ denotes a zero-mean Gaussian with variance $\sigma^2$. Position $x_t$ contains horizontal distance and vertical depth; $f$ reads the Geosteering World Cup 2021 round-1 type log~\citep{alyaev2025gwcdata} at the bit's depth below the base. Gaussian noise is smoothed over 8~ft (2.4384~m), with training standard deviation 9.5 American Petroleum Institute (API) gamma-ray units; the within-layer log ranges from 108 to 271~API. The simulator uses fixed thickness and does not model pinch-outs.

The objective is expected Reservoir Contact Ratio (RCR), the fraction of executed trajectory inside the target (\cref{eq:rcr}):
\begin{equation}
\max_{\pi} \; \mathbb{E}\left[\mathrm{RCR}(\pi)\right],
\label{eq:objective}
\end{equation}
where $\mathbb{E}$ averages over geology and noise, and $\max_\pi$ selects the history-dependent steering policy $\pi$:
\begin{equation}
a_t = \pi\bigl(o_0, a_0, o_1, a_1, \dots, a_{t-1}, o_t\bigr).
\label{eq:policy}
\end{equation}
Our models imitate a return-maximizing demonstrator; RCR is used for evaluation and selection rather than optimized directly.

\subsection{Offline demonstration dataset}
\label{sec:data}
\label{sec:expert-data}
A fixed dual-network DRL+PF agent~\citep{djecta2025iccs} generates complete simulated trajectories, recording
\begin{equation}
(o_t, a_t, r_t, R_t), \qquad R_t = \sum_{i \geq t} r_i,
\label{eq:transition}
\end{equation}
Here $i$ indexes steps from $t$ to the trajectory end; $r_t$ rewards reservoir alignment and trajectory smoothness. The return-to-go $R_t$ conditions the DT on a desired outcome at inference. Each well has 29 steps and a new geological realization. The agent acts $\varepsilon$-greedily with $\varepsilon\in\{0,0.1,0.2\}$ where $\varepsilon$ is the random-action probability, to include recovery behavior; its greedy RCR across the generated dataset is \DataRCREpsZero{} (0.845 on the test wells; Section~\ref{sec:exp-variants}). A vectorized simulator port preserves geology, trajectory, GR and reward calculations; paired evaluation detected no significant demonstrator-RCR difference (Wilcoxon $p=0.71$).

Wells are split 80/10/10 for training, validation and testing before overlapping context windows are constructed. Simulator ground truth supplies training targets
\begin{equation}
b^{\star}_t = [d^{\mathrm{top}}_t, d^{\mathrm{base}}_t] \in \mathbb{R}^2,
\label{eq:belief-target}
\end{equation}
Here $\mathbb{R}^2$ denotes two real-valued components, and $\star$ marks the target. Distances $d_t^{\mathrm{top}}$ and $d_t^{\mathrm{base}}$ are measured in feet below the top and above the base; both are positive inside the layer. The demonstrator receives the same noisy measurements as the DT; its PF estimates reservoir boundaries for action selection. The DT receives recorded observations, actions and returns, not the demonstrator's network state or particles. Appendix~\ref{sec:exp-pfbelief} tests PF-derived targets instead of ground truth.

The simulator generates layered two-dimensional cross-sections~\citep{djecta2025iccs}. The base starts at depth 0 and follows a random walk on a 2-ft (0.6096-m) grid. Dip changes occur with probability 0.016 and are sampled from a kernel density estimate of real-data dip changes; the dip angle is clipped to $\pm0.15$~rad. Larger draws ($>1$~rad) produce at most two faults, within 300--500~ft (91.44--152.4~m) and 800--1100~ft (243.84--335.28~m), with throws up to 20~ft (6.096~m). The well starts horizontally at the layer center; steering begins at 50~ft. The demonstrator's PF uses 10\,000 particles with the same dip dynamics and additional angle noise of standard deviation 0.005~rad. Each foot, a Gaussian likelihood of normalized observed--predicted GR misfit weights the particles; resampling occurs every 25~ft.

Here, demonstrations come from a trained policy rather than human experts. Simulation provides matched observations, actions and boundary labels. Human competition trajectories are reserved for independent evaluation; using them for training would require a separate held-out benchmark. Their evaluation protocol is described in \cref{sec:exp-experts}.

\section{Decision Transformer Baseline}
\label{sec:baseline}

We extend the geosteering DT of~\citet{djecta2025neurips}.

\begin{figure}[pos=!htbp]
\centering
\includegraphics[width=0.8\linewidth]{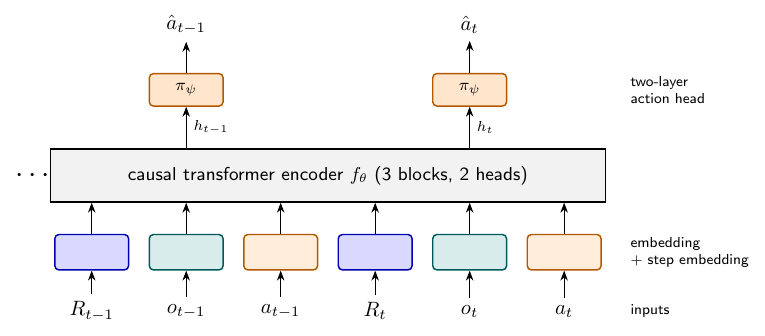}
\caption{Decision Transformer for geosteering, after \citet{chen2021dt}. Return-to-go $R_i$, observation $o_i$ and action $a_i$ inputs are embedded, combined with step embeddings and passed through a causal transformer encoder $f_\theta$. Two-layer action head $\pi_\psi$ (\cref{eq:action-head}) predicts next steering action $\hat a_t$ from hidden state $h_t$ at each observation token.}
\label{fig:dt}
\end{figure}

The Decision Transformer~\citep{chen2021dt} treats offline RL as conditional sequence modeling. For a context length
$K$, the trajectory context at step $t$ is
\begin{equation}
\tau_t = [(R_i, o_i, a_i)]_{i=t-K+1}^{t}.
\label{eq:context}
\end{equation}
The return-to-go $R_i$, observation $o_i$, and action $a_i$ are mapped to a common $d_{\mathrm{model}}$-dimensional
space by separate learned projections,
\begin{equation}
e^{o}_i = W_o o_i + c_o, \qquad e^{a}_i = W_a a_i + c_a, \qquad e^{R}_i = W_R R_i + c_R,
\label{eq:embed}
\end{equation}
Here $e_i^o,e_i^a,e_i^R$ are observation, action and return embeddings; $W_o,W_a,W_R$ and $c_o,c_a,c_R$ are their learned matrices and bias vectors. The superscripts label token types. Each projected
input is combined with a learned step embedding $p_i$, and the inputs are interleaved into a token sequence:
\begin{equation}
Z = \bigl[e^{R}_{t-K+1} + p_{t-K+1},\; e^{o}_{t-K+1} + p_{t-K+1},\; e^{a}_{t-K+1} + p_{t-K+1},\; \dots,\;
e^{R}_t + p_t,\; e^{o}_t + p_t,\; e^{a}_t + p_t\bigr] \in \mathbb{R}^{3K \times d_{\mathrm{model}}}.
\label{eq:tokens}
\end{equation}
Causal transformer blocks combine attention, feed-forward layers, normalization and residual connections~\citep{vaswani2017}. A causal mask prevents each position from attending to future inputs, so the hidden
state at the observation token $o_t$ depends on earlier steps, $R_t$ and $o_t$, without access to $a_t$. The stacked encoder
$f_\theta$ maps the context to this hidden representation $h_t = f_\theta(\tau_t) \in \mathbb{R}^{d_h}$, from which
an action head uses a Gaussian error linear unit (GELU) activation to predict
\begin{equation}
\hat a_t = \pi_\psi(h_t) = W_2\, \mathrm{GELU}(W_1 h_t + c_1) + c_2,
\label{eq:action-head}
\end{equation}
where $W_1,W_2$ and $c_1,c_2$ are the hidden/output matrices and biases, with GELU applied elementwise. Hats denote predictions. The encoder and action-head parameters are $\theta$ and $\psi$; $d_{\mathrm{model}}=d_h=128$ are embedding and hidden-state dimensions. This is a two-layer perceptron with 128 hidden units; the same head, differing only in its input, is used by every variant
of \cref{sec:belief}. Training minimizes the masked squared-error behavior-cloning loss
\begin{equation}
\mathcal{L}_{\mathrm{action}} = \frac{1}{M} \sum_{n=1}^{B} \sum_{i=1}^{K} m_{n,i} \sum_{j=1}^{2} (a_{n,i,j} - \hat a_{n,i,j})^2 .
\label{eq:loss-action}
\end{equation}
Here $B$ is the minibatch size, $n$ indexes sequences, $i$ indexes positions within a context of length $K$, and $j$ indexes the two action components. The binary mask $m_{n,i}$ is one for a valid position and zero for padding; $M=\max(1,\sum_{n=1}^{B}\sum_{i=1}^{K}m_{n,i})$ is the normalization denominator. The recorded target is $a_{n,i,j}$. Errors are summed over action components and averaged over valid positions across the minibatch. Thus, this loss is twice the component-averaged MSE for two actions, with units ft$^2$. Rows of $Z$ are the $3K$ embedded tokens, each of dimension $d_{\mathrm{model}}$. 
\Cref{fig:dt} illustrates the architecture, and \cref{alg:dt} gives the training procedure.

\section{Belief-Aware Decision Transformer}
\label{sec:belief}
The shared encoder, four primary model configurations and deployment-time belief replacement build on our ICML workshop formulation~\citep{djecta2026belief}. The methodological extensions examined here concern how the belief is supervised, represented and used by the action head. PF-derived targets replace geological ground truth during training; a base-distance-and-dip belief supplies directional information omitted by the original two-distance representation; and correction-aware training exposes the action head to target beliefs at selected training positions. Their evaluation tests whether these choices make the learned interface more useful when its physical estimates are corrected, without assuming that a more accurate belief necessarily improves steering. The architecture and correction operator are described below, with the extended training procedures and ablation protocols in Appendices~\ref{sec:exp-ablation}--\ref{sec:exp-remedies}.

\subsection{Boundary prediction and action selection}
\label{sec:dual}
\begin{figure}[pos=!htbp]
\centering
\includegraphics[width=0.9\linewidth]{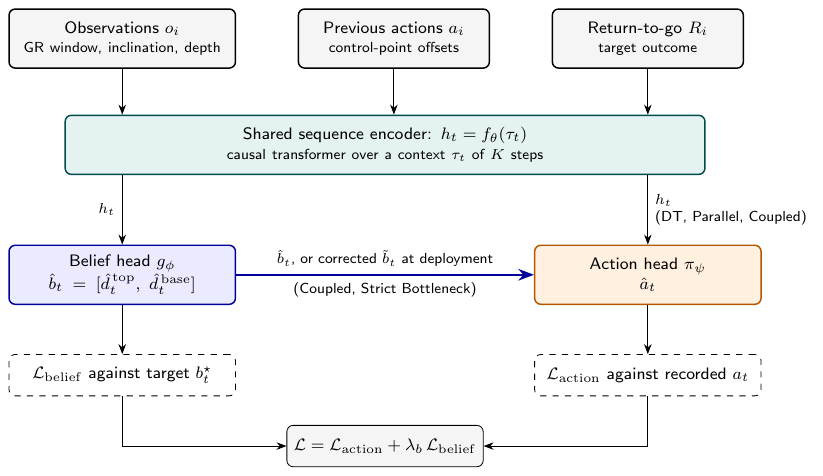}
\caption{Belief-aware sequence model. Shared encoder maps trajectory context $\tau_t$ to $h_t$. Belief head $g_\phi$ estimates distances to reservoir boundaries, $\hat b_t=[\hat d_t^{\mathrm{top}},\hat d_t^{\mathrm{base}}]$. Action head $\pi_\psi$ reads $h_t$ (DT, Parallel), $h_t$ and $\hat b_t$ (Coupled) or $\hat b_t$ alone (Strict Bottleneck); at deployment, corrected belief $\tilde b_t$ can replace $\hat b_t$ (\cref{sec:online}). Training combines action and belief losses (\cref{eq:loss}).}
\label{fig:belief-arch}
\end{figure}

\Cref{fig:belief-arch} shows the architecture. The shared encoder produces $h_t=f_\theta(\tau_t)$. The belief head $g_\phi$, with parameters $\phi$, predicts a $d$-component belief vector,
\begin{equation}
\hat b_t = g_\phi(h_t) \in \mathbb{R}^{d},
\label{eq:belief-head}
\end{equation}
which enters the Coupled model's action head alongside the latent state,
\begin{equation}
\hat a_t = \pi_\psi(h_t, \hat b_t).
\label{eq:coupled}
\end{equation}
or provide its only input in the Strict Bottleneck,
\begin{equation}
\hat a_t = \pi_\psi(\hat b_t),
\label{eq:bottleneck}
\end{equation}
All action heads use the same two-layer perceptron with 128 hidden units; only input dimensions differ. The belief head has the same hidden width, and total parameter counts differ by less than 3\% (\cref{tab:variants}). The bottleneck tests whether the physical estimate alone supports learned steering and correction. A fixed-rule controller was not evaluated: the original belief omits dip, and a rule using the extended base-and-dip belief remains an untested comparison.
\subsection{Model variants}
\label{sec:variants}

We compare four primary architectures (\cref{tab:variants}):
\begin{description}
\item[Decision Transformer (DT).] Selects actions from the transformer state $h_t$, without predicting a belief.
\item[Parallel.] Predicts boundary distances as an auxiliary task. Its action head uses only $h_t$.
\item[Coupled.] Selects actions from both $h_t$ and the predicted distances $\hat b_t$ (\cref{eq:coupled}).
\item[Strict Bottleneck.] Selects actions only from $\hat b_t$ (\cref{eq:bottleneck}).
\end{description}

Adjacent variants isolate auxiliary supervision, action conditioning on belief, and removal of the latent action input, respectively.

Additional variants use PF-derived targets (Appendix~\ref{sec:exp-pfbelief}) or base distance and dip, with or without correction-aware training, which supplies target beliefs to the action head at selected training positions (Appendix~\ref{sec:exp-remedies}).

\begin{table}[pos=!htbp]
\centering
\caption{Compared model variants. Adjacent rows differ in a single architectural choice; action heads use a common two-layer perceptron design; only input dimensions differ.}
\label{tab:variants}
\begin{tabular}{llll}
\toprule
Model & Belief prediction & Action input & Parameters \\
\midrule
Decision Transformer & No & $h_t$ (128) & 620\,546 \\
Parallel & Yes & $h_t$ (128) & 637\,316 \\
Coupled & Yes & $(h_t, \hat b_t)$ (130) & 637\,572 \\
Strict Bottleneck & Yes & $\hat b_t$ (2) & 621\,188 \\
\bottomrule
\end{tabular}
\end{table}

\subsection{Belief targets and joint training}
\label{sec:structured}
\label{sec:objective}
For the original models, $d=2$ and the prediction is
\begin{equation}
\hat b_t = [\hat d^{\mathrm{top}}_t, \hat d^{\mathrm{base}}_t],
\label{eq:belief}
\end{equation}
with the signed distances defined in \cref{eq:belief-target}. Their true sum equals the fixed 15-ft thickness, so they contain one independent degree of freedom. Both are retained for physical readability and compatibility with variable-thickness layers; \cref{sec:exp-variants} tests the consequences of this redundancy. No predictive uncertainty is estimated.

The belief objective sums squared errors over standardized components and averages over valid minibatch positions,
\begin{equation}
\mathcal{L}_{\mathrm{belief}} = \frac{1}{M} \sum_{n=1}^{B} \sum_{i=1}^{K} m_{n,i} \sum_{j=1}^{d} (b^\star_{n,i,j} - \hat b_{n,i,j})^2,
\label{eq:loss-belief}
\end{equation}
where $j$ indexes the $d$ belief components, $b^\star_{n,i,j}$ is the target, and $\hat b_{n,i,j}$ is the prediction; both denote standardized values in this loss only. The minibatch indices, mask and denominator are those of \cref{eq:loss-action}. No division by $d$ is applied. The total loss combines the action and belief squared-error objectives,
\begin{equation}
\mathcal{L} = \mathcal{L}_{\mathrm{action}} + \lambda_b \mathcal{L}_{\mathrm{belief}}, \qquad \lambda_b \geq 0.
\label{eq:loss}
\end{equation}
with $\lambda_b$ the nonnegative belief-loss weight, using simulator targets or PF estimates (Appendix~\ref{sec:exp-pfbelief}). In the Coupled model, action gradients also pass through the belief head. Thus, physical supervision and steering jointly shape its outputs. Appendix~\ref{app:training} gives the training algorithms.

The joint objective does not impose an exact geometric constraint on the predictions. In particular, the two predicted distances need not sum to the known thickness, even though their targets do. The belief-error and thickness-consistency measures therefore test whether physical interpretation survives joint optimization. This is especially relevant when the action head has no direct access to the latent representation.

\subsection{Online belief correction}
\label{sec:online}
All network parameters remain frozen at deployment. At selected steps, a corrected estimate $\tilde b_t$ replaces $\hat b_t$, giving $\pi_\psi(h_t,\tilde b_t)$ in the Coupled model and $\pi_\psi(\tilde b_t)$ in the Strict Bottleneck. The experiments compare true-boundary replacement (oracle reference) with the posterior mean from the demonstrator's particle filter (realistic setting), run along the policy's executed trajectory using its GR measurements. Only the belief input changes; no policy retraining occurs. The particle filter assimilates observations along the trajectory actually drilled by the policy, so its estimates can differ from those obtained along demonstrator paths. The oracle experiment isolates the effect of supplying accurate physical inputs, while the filter experiment tests whether a measurement-based estimate can provide that benefit under the same correction schedule.

\section{Experiments and Results}
\label{sec:experiments}

\subsection{Metrics and evaluation protocol}
\label{sec:metrics}

Decision quality is assessed using action mean squared error (MSE) and RCR. Action MSE measures local prediction accuracy, the squared
error of the predicted action against the demonstrator's on the test wells' recorded steps (ft$^2$), and is included
mainly to contrast token-level and trajectory-level behavior. Following the implementation, action MSE sums squared errors over the two action components and averages over evaluated steps. Training uses the same component reduction over all valid context positions; evaluation scores the final position of each context window. Belief MAE, defined below, is a separate evaluation metric. The primary metric is
\begin{equation}
\mathrm{RCR} = \frac{1}{L} \sum_{\ell=1}^{L} \mathbf{1}\left[x_\ell \in \Rcal\right],
\label{eq:rcr}
\end{equation}
where $L$ is the number of executed trajectory points (the 1,450 drilled feet, equivalent to 441.96~m), $x_\ell$ is the bit position at point
$\ell$, and $\Rcal$ is the target reservoir region. The indicator $\mathbf{1}[\cdot]$ equals 1 if its argument is
true and 0 otherwise. A point is inside $\Rcal$ if it lies strictly between the true top and base of the layer at
that horizontal position.

Two additional definitions are used for the baseline evaluation. A test well is \emph{hard} if its base contains a
fault whose throw exceeds half the layer thickness, $h/2 = 7.5$~ft (2.286~m), where $h$ is layer thickness. A well held at the center of the layer would
therefore leave the target unless steered across the fault. In the simulator, the base changes by at most
0.076~ft per foot (0.076~m/m) along a dip, whereas a fault is distributed over three feet (0.9144~m) and has a steepest step exceeding
0.78~ft per foot (0.78~m/m). We identify a fault as a contiguous run of feet over which the base changes by more than
0.1~ft per foot (0.1~m/m); its throw is the total base change over that run. This threshold separates faults from dips in the
present simulator. Classification uses only the well's
geology and is independent of the model trajectory.

A well is drilled \emph{fully in the layer} if all $L$ drilled feet are inside $\Rcal$, equivalently if its RCR is 1.
We report the proportion of the $W$ test wells satisfying this condition,
\begin{equation}
F = \frac{1}{W} \sum_{w=1}^{W} \mathbf{1}\left[\mathrm{RCR}_w = 1\right].
\label{eq:full-containment}
\end{equation}
Whereas RCR counts drilled feet, $F$ counts wells: an exit of any length excludes a well from full containment.
Here, $w$ indexes wells, $\mathrm{RCR}_w$ is well $w$\textquotesingle s contact ratio, $W$ is the number of test wells, and $F$ is a fraction, reported as $100F\%$.

For the belief-aware models, belief quality is measured by the mean absolute error of the predicted boundary
distances along the trajectory the model steers:
\begin{equation}
\mathrm{BE}_k = \frac{1}{N} \sum_{t=1}^{N} \bigl| d^k_t - \hat d^k_t \bigr|, \quad k \in \{\mathrm{top},
\mathrm{base}\},
\label{eq:be}
\end{equation}
Here $\mathrm{BE}_k$ is boundary $k$\textquotesingle s mean absolute error, and $N$ counts evaluated timesteps; $t$ enumerates them across test trajectories. Superscript $k$ selects true and predicted top/base distances. Because the thickness is constant, a belief that respects the geometry has
$\hat d^{\mathrm{top}}_t + \hat d^{\mathrm{base}}_t = h$; we report the standard deviation (SD) of this sum as a variability check. A small SD alone does not exclude a constant bias relative to $h$. To
compare variants beyond seed-level variability, we pair them on the same test wells: each well's RCR is averaged over
a model's four seeds, and we report the mean difference with a 95\% bootstrap confidence interval (CI) and a two-sided Wilcoxon
signed-rank test.

\subsection{Experimental setup}
\label{sec:setup}

The original architecture variants use the same transformer backbone and training budget (\cref{tab:config}); the remedy experiments use the shorter budget specified in Appendix~\ref{sec:exp-remedies}. Each variant is trained with
four random seeds, and we report the mean and standard deviation over the seeds on the held-out test wells. Every model is evaluated in closed loop: it drills each test well in the simulator, conditioned on a target
return equal to the 90th percentile of the training wells' returns, and the demonstrator drills the same wells for
reference. The checkpoint of each run is the one with the best closed-loop RCR on validation wells, checked every
10 epochs; the selected checkpoints come from epochs \EpochsSelected{} (\EpochsSelectedKOne{} for $K = 1$).

\begin{table}[pos=!htbp]
\centering
\caption{Experimental configuration.}
\label{tab:config}
\begin{tabular}{ll}
\toprule
Category & Value \\
\midrule
Episodes & Simulated wells of 29 steps \\
Demonstration source & Fixed dual-network DRL+PF policy, $\varepsilon$-greedy ($\varepsilon \in \{0, 0.1, 0.2\}$) \\
Train/Val/Test split & 80/10/10, split by well \\
Random seeds & 4 \\
Test trajectories & Drilled in closed loop \\
GR noise & simulator model, std.\ 9.5~API (shifted test set: twice the variance) \\
Context length $K$ & 20 (baseline study: 1, 5, 10, 20, 29) \\
Hidden size & 128 \\
Feed-forward size & 512 \\
Transformer blocks & 3 \\
Attention heads & 2 (baseline study: 2 vs.\ 4) \\
Action and belief heads & two-layer perceptrons, 128 hidden units \\
Dropout & 0.1 \\
Optimizer & Adam \\
Learning rate & $1 \times 10^{-4}$ \\
Batch size & 64 \\
Epochs & 200 (selected checkpoints: epochs \EpochsSelected; \EpochsSelectedKOne{} for $K=1$) \\
Action / belief loss & Squared error, summed over components; belief standardized; $\lambda_b = 1$ \\
Return-to-go target & 90th percentile of training-well returns \\
Model selection & best closed-loop RCR on validation wells \\
\bottomrule
\end{tabular}
\end{table}

\subsection{Baseline: attention heads and context length}
\label{sec:exp-baseline}

At $K=20$, four attention heads give no gain in closed-loop test RCR over two. We therefore retain two heads.

\begin{figure}[pos=!htbp]
\centering
\includegraphics[width=0.9\linewidth]{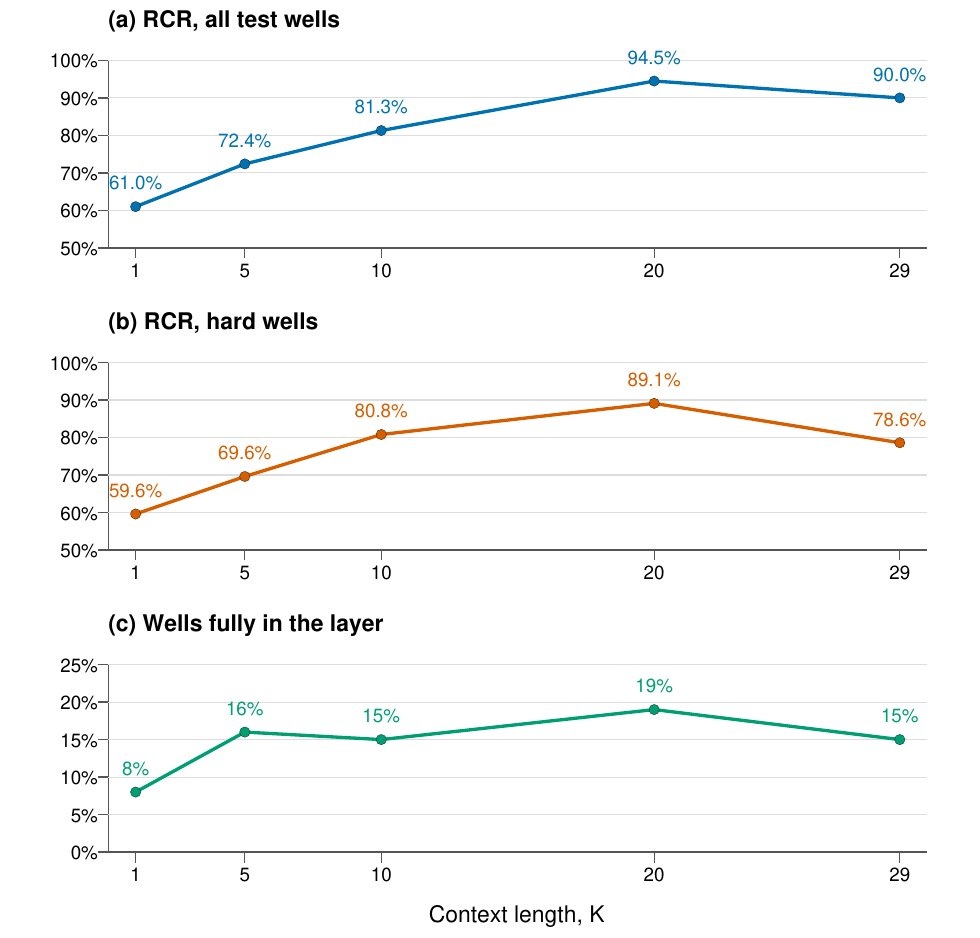}
\caption{Effect of context length $K$ on (a) RCR across all test wells, (b) RCR on hard wells, and
(c) proportion $F$ of wells fully contained in layer (\cref{eq:full-containment}). Panels (a) and (c) use
all test wells; panel (b) uses hard wells, classified from fault throw as defined in \cref{sec:metrics}.
All values are percentages and correspond to
\cref{tab:context}. Highest value in each panel occurs at $K = 20$; extending context to $K = 29$ reduces
all three measures. Points show reported values; connecting lines are visual guides.}
\label{fig:context-rcr}
\end{figure}

\begin{figure}[pos=!htbp]
\centering
\includegraphics[width=0.5\linewidth]{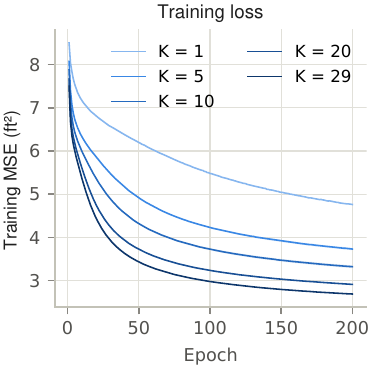}
\caption{Training mean squared error (MSE, ft$^2$; 1 ft$^2$ = 0.0929 m$^2$) for different context lengths $K$. Curves show mean over
four seeds. Distinct colors identify context lengths; only training curves are shown, without uncertainty bands.}
\label{fig:context-loss}
\end{figure}

\begin{figure}[pos=!htbp]
\centering
\includegraphics[width=0.9\linewidth]{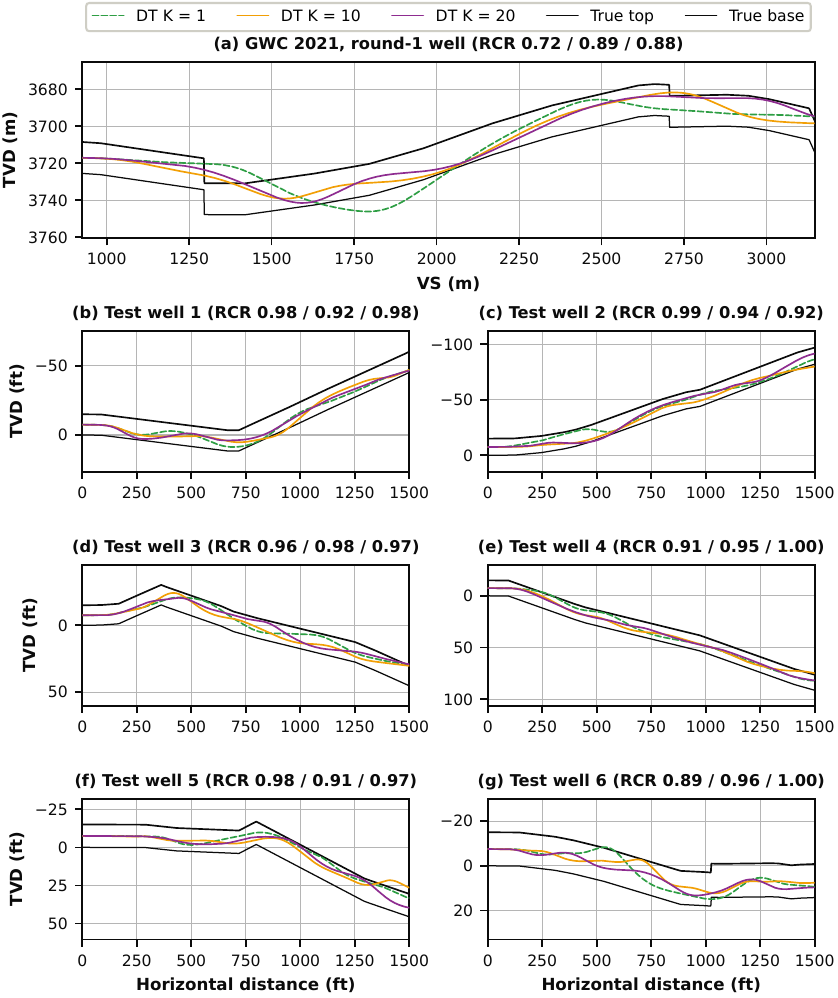}
\caption{Trajectories for DT context lengths $K = 1$, $10$ and $20$ relative to true reservoir boundaries.
(a) Geosteering World Cup 2021, round-1 well; (b)--(g) six test wells. Panel titles report RCR in order
$K = 1/10/20$. Competition well uses vertical section (VS, horizontal distance from kickoff) and true vertical depth (TVD) in meters; test wells use horizontal distance and TVD in feet. TVD increases downward.}
\label{fig:trajectories}
\end{figure}

Across $K\in\{1,5,10,20,29\}$, the 20-step context maximizes overall RCR, hard-well RCR and full containment (\cref{tab:context,fig:context-rcr}). Extending history to the full 29-step well lowers these measures from 94.5\%, 89.1\% and 19\% to 90.0\%, 78.6\% and 15\%, respectively. Full containment is not monotonic for shorter contexts. These context-length results come from different runs than the architecture comparison in \cref{tab:decision}. At 50-ft (15.24-m) spacing, the selected history spans 1000~ft (304.8~m). Training curves and example trajectories (\cref{fig:context-loss,fig:trajectories}) complement, but cannot replace, aggregate closed-loop evaluation.

\begin{table}[pos=!htbp]
\centering
\caption{Context-length evaluation of Decision Transformer. RCR and proportion of wells fully in layer are reported as percentages. All-well and full-containment measures use all test wells; hard-well
RCR uses wells with fault throw greater than 7.5~ft (\cref{sec:metrics}). Values are summary estimates;
uncertainty intervals are not shown.}
\label{tab:context}
\begin{tabular*}{\linewidth}{@{\extracolsep{\fill}}lccccc@{}}
\toprule
Context length $K$ & 1 & 5 & 10 & 20 & 29 \\
\midrule
RCR, all test wells & 61.0\% & 72.4\% & 81.3\% & 94.5\% & 90.0\% \\
RCR, hard wells & 59.6\% & 69.6\% & 80.8\% & 89.1\% & 78.6\% \\
Wells fully in the layer & 8\% & 16\% & 15\% & 19\% & 15\% \\
\bottomrule
\end{tabular*}

\end{table}

\subsection{Decision and belief quality}
\label{sec:exp-variants}

All sequence models exceed their demonstrator's mean RCR (\cref{tab:decision}); the DT does so on \BetterDtDemo{} of test wells. Return conditioning, continuous actions beyond the demonstrator's 289-action grid, and trajectory-based checkpoint selection may contribute, but their effects were not isolated.

Among the four primary models, Parallel performs best: its paired RCR gain over DT is \DiffParallelDT{} (95\% CI \CIParallelDT, \PParallelDT). Coupled and Strict Bottleneck also improve on DT (\DiffCoupledDT, \CICoupledDT; \DiffBottleneckDT, \CIBottleneckDT). Explicit belief conditioning adds no gain over auxiliary prediction: Coupled trails Parallel by \DiffCoupledParallel{} (\CICoupledParallel, \PCoupledParallel).

\begin{figure}[pos=!htbp]
\centering
\includegraphics[width=\linewidth]{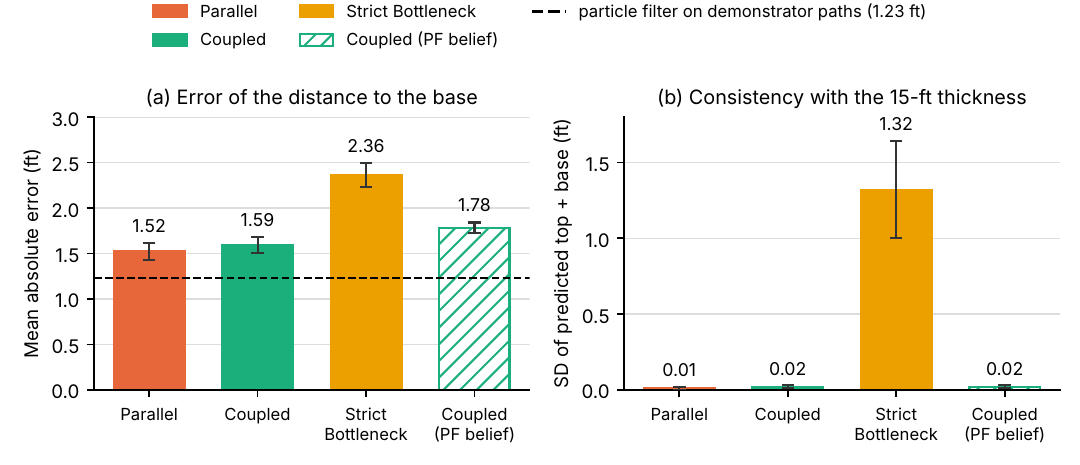}
\caption{Belief accuracy and geometric consistency for structured-belief models. (a) Mean absolute error
of predicted distance to reservoir base (ft; 1 ft = 0.3048 m). Dashed line shows particle filter's mean error on demonstrator's paths (1.23~ft). (b) Standard deviation of sum of predicted top and base distances; a
geometrically consistent belief has a constant sum equal to 15-ft layer thickness. Bars show means and error
bars show one standard deviation across four seeds. ``Coupled (PF belief)'' denotes model trained with
particle-filter belief targets.}
\label{fig:belief-trace}
\end{figure}

Parallel and Coupled predict the base within \BEParallel{} and \BECoupled~ft on average, with nearly constant distance sums (\cref{tab:belief,fig:belief-trace}). The PF reference error, \PFErrData~ft, is measured on demonstrator trajectories. Strict Bottleneck has the largest base error (\BEBottleneck~ft) and thickness inconsistency (sum SD \SumSDBottleneck~ft). This suggests its redundant outputs encode additional action-relevant information; competitive steering alone does not establish physical fidelity or formal belief sufficiency.

\begin{table}[pos=!htbp]
\centering
\caption{Decision performance on held-out test wells (mean $\pm$ standard deviation over four seeds).
Action MSE in ft$^2$ (1 ft$^2$ = 0.0929 m$^2$); RCR as a fraction of trajectory (0--1). Demonstrator drills same wells.}
\label{tab:decision}
\begin{tabular}{lcc}
\toprule
Model & Action MSE (ft$^2$) $\downarrow$ & RCR $\uparrow$ \\
\midrule
DRL+PF demonstrator & --- & 0.845 \\ \midrule
Decision Transformer & 6.88 $\pm$ 0.37 & 0.905 $\pm$ 0.009 \\
Parallel & 6.56 $\pm$ 0.35 & 0.917 $\pm$ 0.002 \\
Coupled & 6.69 $\pm$ 0.29 & 0.912 $\pm$ 0.007 \\
Strict Bottleneck & 6.70 $\pm$ 0.36 & 0.913 $\pm$ 0.004 \\ \midrule
Coupled, belief learned from the PF & \textbf{6.32 $\pm$ 0.01} & \textbf{0.917 $\pm$ 0.003} \\
\bottomrule
\end{tabular}

\end{table}

\begin{table}[pos=!htbp]
\centering
\caption{Belief-prediction error (mean absolute error, ft; 1 ft = 0.3048 m) for structured-belief models along trajectories
they steer on test wells, and standard deviation of $\hat d^{\mathrm{top}} + \hat d^{\mathrm{base}}$, which
is 0 for a belief consistent with constant 15-ft thickness (mean $\pm$ standard deviation over four seeds).}
\label{tab:belief}
\begin{tabular}{lccc}
\toprule
Model & Base error (ft) $\downarrow$ & Top error (ft) $\downarrow$ & SD of $\hat d^{\mathrm{top}} + \hat d^{\mathrm{base}}$ (ft) \\
\midrule
Parallel & \textbf{1.52 $\pm$ 0.09} & \textbf{1.52 $\pm$ 0.09} & \textbf{0.01 $\pm$ 0.01} \\
Coupled & 1.59 $\pm$ 0.09 & 1.59 $\pm$ 0.09 & 0.02 $\pm$ 0.01 \\
Strict Bottleneck & 2.36 $\pm$ 0.13 & 2.27 $\pm$ 0.14 & 1.32 $\pm$ 0.32 \\
Coupled, belief learned from the PF & 1.78 $\pm$ 0.06 & 1.78 $\pm$ 0.06 & 0.02 $\pm$ 0.01 \\
\bottomrule
\end{tabular}

\end{table}

\subsection{Offline-to-online belief correction}
\label{sec:exp-correction}

We double GR-noise variance and correct beliefs at a randomly selected fraction $p\in\{0,0.05,0.10,0.20\}$ of steps. Here $p$ is the correction fraction; $p$ in statistical tests denotes the test p-value. A fixed seed pairs correction positions across models and oracle/PF settings. Encoder and action-head parameters remain frozen. DT and Parallel are evaluated only at $p=0$, since their actions do not use belief predictions.

\begin{figure}[pos=!htbp]
\centering
\includegraphics[width=0.9\linewidth]{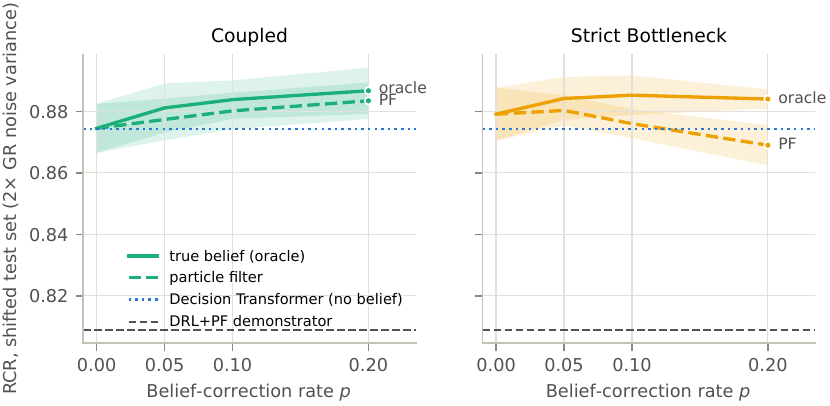}
\caption{Offline-to-online belief correction on shifted test set (twice training GR-noise variance). Solid:
ground-truth belief replacement (oracle reference); dashed: particle-filter correction (realistic setting). Shaded
regions show one standard deviation across four seeds; dotted and dashed gray lines indicate DT and demonstrator performance, respectively, on matched wells. For Coupled model, RCR increases as a larger fraction $p$ of decisions uses corrected belief. Original
Strict Bottleneck does not show same response.}
\label{fig:correction}
\end{figure}

Sensor degradation reduces every policy's RCR (\cref{tab:correction,fig:correction}); Parallel remains most robust (\RCRShiftParallel, \ShiftDiffParallelDT{} over DT, \ShiftPParallelDT). At $p=0.20$, Coupled improves by \CorrCoupledOracle{} with true beliefs (\CorrPCoupledOracle) and \CorrCoupledPf{} with PF estimates (\CorrPCoupledPf), recovering \PFShareOfOracle{} of the oracle gain without retraining. Strict Bottleneck has no statistically supported oracle improvement (\CorrBottleneckOracle, \CorrPBottleneckOracle), and PF correction reduces its RCR (\CorrBottleneckPf, \CorrPBottleneckPf).

Supporting analyses test action-input dependence (Appendix~\ref{sec:exp-ablation}), PF-derived training targets (Appendix~\ref{sec:exp-pfbelief}), and base-and-dip beliefs with correction-aware training (Appendix~\ref{sec:exp-remedies}). These distinguish the effects of the available information, target source and exposure to corrected inputs.

\begin{table}[pos=!htbp]
\centering
\caption{RCR ($\uparrow$) on shifted test set (twice training GR-noise variance) as a function of
belief-correction rate $p$ (mean $\pm$ standard deviation over four seeds). Oracle: predicted belief is
replaced with ground truth at corrected steps. PF (realistic): belief is replaced with particle-filter
estimate.}
\label{tab:correction}
\begin{tabular}{llcccc}
\toprule
Model & Correction & $p = 0$ & $p = 0.05$ & $p = 0.10$ & $p = 0.20$ \\
\midrule
DRL+PF demonstrator & none & 0.809 & --- & --- & --- \\
Decision Transformer & none & 0.874 $\pm$ 0.007 & --- & --- & --- \\
Parallel & none & 0.891 $\pm$ 0.011 & --- & --- & --- \\ \midrule
Coupled & oracle & 0.874 $\pm$ 0.008 & 0.881 $\pm$ 0.008 & 0.884 $\pm$ 0.006 & 0.887 $\pm$ 0.008 \\
Coupled & PF (realistic) & 0.874 $\pm$ 0.008 & 0.877 $\pm$ 0.007 & 0.880 $\pm$ 0.006 & 0.883 $\pm$ 0.006 \\ \midrule
Strict Bottleneck & oracle & 0.879 $\pm$ 0.009 & 0.884 $\pm$ 0.007 & 0.885 $\pm$ 0.006 & 0.884 $\pm$ 0.003 \\
Strict Bottleneck & PF (realistic) & 0.879 $\pm$ 0.009 & 0.880 $\pm$ 0.005 & 0.876 $\pm$ 0.005 & 0.869 $\pm$ 0.007 \\ \midrule
Coupled, PF-learned belief & oracle & 0.887 $\pm$ 0.005 & 0.892 $\pm$ 0.005 & 0.893 $\pm$ 0.005 & 0.893 $\pm$ 0.004 \\
Coupled, PF-learned belief & PF (realistic) & 0.887 $\pm$ 0.005 & 0.890 $\pm$ 0.006 & 0.888 $\pm$ 0.006 & 0.891 $\pm$ 0.005 \\
\bottomrule
\end{tabular}

\end{table}

\subsection{Comparison with human experts}
\label{sec:exp-experts}

Round 1 of Geosteering World Cup 2021 provides paths and boundary interpretations for \NPlayers{} participants steering the same well~\citep{cheraghi2025gwc,alyaev2025gwcdata}. Its 17~m target layer contains two faults and displacements up to $\pm27$~m. We evaluate the lateral after landing using vertical section (VS), the horizontal distance from kickoff, VS~$=1000$--3146~m; the models were not trained to land wells.

The true base is mapped onto the simulator's 29-step lateral, with depth scaled so the target thickness becomes 15 simulator units. This preserves whether a point is inside the layer and hence its RCR. Each policy is initialized from the player's path over the preceding 50 simulator units and evaluated against that player over the same remaining stretch, ending where the player stopped. The simulator uses the competition's type log, so this does not test an entirely unseen measurement model. Policies use simulator noise and decision spacing; participants used competition tools under time limits.

\begin{figure}[pos=!htbp]
\centering
\includegraphics[width=0.9\linewidth]{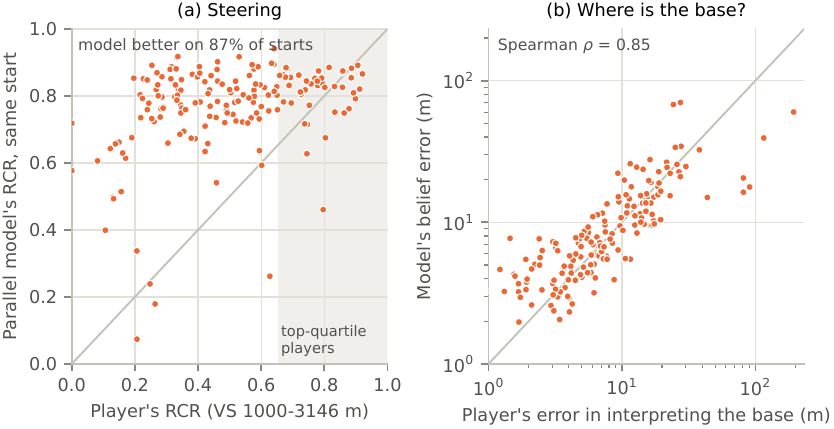}
\caption{Parallel model against \NPlayers{} players of round 1 of Geosteering World Cup 2021, one dot per
player. (a) player's RCR after VS~$= 1000$~m against model's from player's own start (mean of four seeds);
shaded band is top quartile of players. (b) player's error in interpreting base at bit against
model's belief error along player's path (mean over stretch).}
\label{fig:experts}
\end{figure}

All sequence policies outperform the mean participant from paired starts (\cref{tab:experts,fig:experts}). Parallel achieves \ExpParallelRCR{} versus the players' \PlayerRCR, exceeding the participant at \ExpParallelBetter{} of starts. Against the top quarter, Parallel's difference is \ExpParallelTopDiff{} (\ExpParallelTopP), and other original sequence models are within 0.015. These results support comparable reservoir contact under this protocol, not operational superiority.

Along players' recorded paths, Parallel's median base error is \ExpParallelBelief~m versus \PlayerBelief~m for their interpretations (\ExpParallelBeliefP). Coupled and Strict Bottleneck have larger errors (\ExpCoupledBelief{} and \ExpBottleneckBelief~m). Participant and model errors correlate strongly (Spearman rank correlation $\rho=\ExpBeliefCorr$); ambiguous GR signatures outside the target challenge both. Participant interpretation error also correlates with RCR ($\rho=\PlayerBeliefRCRCorr$). Action agreement is only moderate (offset correlation \ExpActionCorr, same direction at \ExpActionSign{} of steps), so similar outcomes do not imply similar decisions.

Appendix~\ref{sec:exp-remedies} interprets the additional variants in \cref{tab:experts}; none establishes superiority over the top quartile after Holm correction~\citep{holm1979}.

\begin{table}[pos=!htbp]
\centering
\caption{Steering after landing on round 1 of Geosteering World Cup 2021: RCR over VS~$= 1000$--3146~m, each
policy started from each player's own position (sequence models: mean of four seeds). ``vs.\ player'': paired
difference over starts, with a 95\% bootstrap interval; ``Better'': share of starts from which policy's
RCR exceeds player's. Right: starts of players in top quartile of RCR, with a Wilcoxon test. Lower part: extensions in Appendices~\ref{sec:exp-pfbelief} and~\ref{sec:exp-remedies}.}
\label{tab:experts}
\small
\begin{tabular}{lccccc}
\toprule
 & \multicolumn{3}{c}{All 172 starts} & \multicolumn{2}{c}{Starts of the top-quartile players} \\
\cmidrule(lr){2-4}\cmidrule(lr){5-6}
Policy & RCR & vs.\ the player (95\% CI) & Better & RCR & vs.\ the player \\
\midrule
Players & 0.492 & --- & --- & 0.784 & --- \\ \midrule
DRL+PF demonstrator & 0.743 & $+0.251$ $[+0.208, +0.292]$ & 81\% & 0.722 & $-0.062$ ($p = 0.214$) \\
Decision Transformer & 0.737 & $+0.245$ $[+0.211, +0.278]$ & 84\% & 0.770 & $-0.014$ ($p = 0.462$) \\
Parallel & 0.768 & $+0.275$ $[+0.243, +0.307]$ & 87\% & 0.812 & $+0.028$ ($p = 0.085$) \\
Coupled & 0.747 & $+0.254$ $[+0.221, +0.288]$ & 86\% & 0.788 & $+0.005$ ($p = 0.603$) \\
Strict Bottleneck & 0.740 & $+0.248$ $[+0.216, +0.280]$ & 85\% & 0.792 & $+0.008$ ($p = 0.440$) \\ \midrule
Coupled, PF-learned belief & 0.777 & $+0.284$ $[+0.253, +0.315]$ & 89\% & 0.813 & $+0.029$ ($p = 0.062$) \\
Coupled, $[d^{base}$, dip$]$ & 0.762 & $+0.270$ $[+0.238, +0.302]$ & 88\% & 0.802 & $+0.018$ ($p = 0.125$) \\
Coupled, $[d^{base}$, dip$]$, corr.-aware & 0.761 & $+0.269$ $[+0.236, +0.302]$ & 88\% & 0.813 & $+0.029$ ($p = 0.035$) \\
Bottleneck, $[d^{base}$, dip$]$ & 0.731 & $+0.239$ $[+0.207, +0.272]$ & 85\% & 0.781 & $-0.003$ ($p = 1.000$) \\
Bottleneck, $[d^{base}$, dip$]$, corr.-aware & 0.765 & $+0.273$ $[+0.243, +0.303]$ & 88\% & 0.826 & $+0.042$ ($p = 0.018$) \\
\bottomrule
\end{tabular}

\end{table}

\section{Discussion and Limitations}
\label{sec:discussion}
Auxiliary boundary prediction improves steering even when actions do not directly use those estimates. This suggests physical supervision helps shape the shared representation. The Coupled model's input ablation further shows stronger dependence on latent features than explicit estimates (Appendix~\ref{sec:exp-ablation}).

Useful correction requires more than named physical outputs. The Strict Bottleneck can steer competitively while violating the fixed-thickness relationship. Replacing its predictions with physically consistent estimates changes the action head's input distribution, offering a possible explanation for weak correction gains. Base-and-dip beliefs and exposure to corrected inputs during training improve its response to accurate replacements, but PF estimates yield smaller gains (Appendix~\ref{sec:exp-remedies}). Both representation and estimator accuracy therefore matter.

For operators, boundary predictions provide inspectable quantities and a limited interface for incorporating updated information without policy retraining. The small additional head reuses simulator labels; PF-derived targets offer an alternative when true boundaries are unavailable (Appendix~\ref{sec:exp-pfbelief}). These benefits remain subject to the physical accuracy of the estimates. Context length and checkpoint selection likewise require executed-trajectory evaluation, because lower prediction loss does not consistently imply better steering.

The evidence is limited to one synthetic geological setting with fixed thickness, one type log and controlled sensor degradation. More complex geology may require richer beliefs. Oracle correction is a diagnostic reference, not a deployable estimator or guaranteed performance bound. The human comparison uses a simulator analog after landing and does not reproduce competition tools or time constraints. Neither that comparison nor the correction experiments establish field performance. Fixed-rule steering with base distance and dip, probabilistic boundary estimates, and validation across geological regimes remain future work.

\section{Conclusions}
\label{sec:conclusions}
Decision Transformers trained on simulated drilling trajectories improve reservoir contact over their reinforcement-learning demonstrator in the architecture comparison. Predicting reservoir-boundary distances as an auxiliary task further improves steering and exposes physical estimates for inspection. The context evaluation favors an intermediate history over the full well, supporting model selection based on executed trajectories.

Under degraded sensor conditions, particle-filter updates improve the Coupled model's steering without retraining. Restricting actions to two boundary distances does not ensure accurate estimates or useful correction. Combining base distance and dip with correction-aware training improves the strict bottleneck's response to accurate updates, although particle-filter gains remain smaller than gains from true values.

The policies achieve outcomes comparable to the top quarter of human participants in a simulator analog of a competition well. The findings support physical auxiliary supervision and a carefully trained correction interface; validation across geological settings and field conditions is required before operational deployment.

\section*{CRediT authorship contribution statement}
\textbf{Hibat Errahmen Djecta:} Conceptualization, Methodology, Software, Data curation, Formal analysis, Investigation, Validation, Visualization, Writing -- original draft, Writing -- review and editing.
\textbf{Sergey Alyaev:} Supervision, Writing -- review and editing.
\textbf{Kristian Fossum:} Supervision, Writing -- review and editing.
\textbf{Reidar B. Bratvold:} Supervision, Writing -- review and editing.
\textbf{Dan Sui:} Supervision, Writing -- review and editing.

\section*{Declaration of competing interest}
The authors declare that they have no known competing financial interests or personal relationships
that could have appeared to influence the work reported in this paper.

\section*{Declaration of generative AI and AI-assisted technologies in the manuscript preparation process}
During the preparation of this manuscript, the authors used Claude (Anthropic) and ChatGPT (OpenAI)
to assist with language editing, readability, manuscript formatting, and writing and revising research code. After using these tools, the authors
reviewed and edited the content as needed and take full responsibility for the content of the published article.

\section*{Computer Code Availability}
\begin{description}
\item[Name of the code:] belief-dt-geosteering
\item[Developer and contact:] Hibat Errahmen Djecta, NORCE Research AS, hidj@norceresearch.no
\item[Year first available:] 2026
\item[Hardware requirements:] Training was performed on NVIDIA RTX 4090 GPUs. A GPU is recommended for full training; evaluation and tests can run on a CPU.
\item[Program language:] Python 3.10 or newer
\item[Software required:] PyTorch 2.1 or newer, NumPy, pandas, SciPy; optional: matplotlib, pytest
\item[Program size:] about 4800 lines of Python (600 kB); data 66 MB
\item[License:] MIT
\item[Source code:] \url{https://github.com/Djecta1005/belief-dt-geosteering}
\end{description}
The implementation of the Decision Transformer and belief-aware variants, the geosteering simulator and particle-filter demonstrator, and scripts for training, closed-loop evaluation and comparison with human experts are available at \url{https://github.com/Djecta1005/belief-dt-geosteering}. The repository includes a README with installation instructions, dependencies, data preparation and commands for training and evaluation, a user guide describing inputs, outputs and options, a tutorial, and automated tests. The code is distributed under the MIT license; this license does not cover the datasets.

\section*{Data availability}
The Geosteering World Cup 2021 expert data are available on Zenodo~\citep{alyaev2025gwcdata} (\url{https://doi.org/10.5281/zenodo.15190744}). DT datasets, simulator inputs, trained models and per-well results are available on Hugging Face~\citep{djectadata} (\url{https://doi.org/10.57967/hf/12369}). Download commands and file locations are documented in the code repository.

\FloatBarrier
\appendix
\counterwithin{figure}{section}
\counterwithin{table}{section}
\counterwithin{equation}{section}
\FloatBarrier
\section{Nomenclature}
\label{app:nomenclature}

\begin{table}[pos=!htbp]
\centering
\caption{Nomenclature.}
\label{tab:nomenclature}
\small
\begin{tabular}{llll}
\toprule
Symbol & Meaning & Symbol & Meaning \\
\midrule
$t$ & drilling step (every 50~ft) & $s_t$ & true (hidden) state at step $t$ \\
$o_t$ & observation at step $t$ & $a_t$ & steering action (control-point offsets) \\
$r_t$ & reward at step $t$ & $R_t$ & return-to-go from step $t$ \\
$\mathcal{D}$ & offline dataset & $\tau_t$ & trajectory context window \\
$K$ & context (sequence) length & $b^\star_t$ & belief training target \\
$\hat b_t$ & predicted belief & $\tilde b_t$ & corrected belief \\
$d^{\mathrm{top}}, d^{\mathrm{base}}$ & distances below the top, above the base & $h_t$ & shared hidden
representation \\
$f_\theta$ & sequence encoder & $g_\phi$ & belief head \\
$\pi_\psi$ & action head & $\lambda_b$ & belief-loss weight \\
$x_t$ & bit position & $h$ & layer thickness (15~ft) \\
$\delta_{\max}$ & max.\ control-point offset & $r_{\min}$ & minimum curve radius \\
$\epsilon_t$ & measurement noise & $y_t$ & GR measurement \\
$d_h$ & hidden dimension & $p$ & belief-correction rate \\
$F$ & fraction of fully contained wells & $W$ & number of test wells \\
GR & gamma-ray log & RCR & Reservoir Contact Ratio \\
LWD & logging-while-drilling & TVD & true vertical depth \\
DT & Decision Transformer & DRL & deep reinforcement learning \\
PF & particle filter & POMDP & partially observable Markov decision process \\
\bottomrule
\end{tabular}
\end{table}

\FloatBarrier
\section{Training Procedures}
\label{app:training}

\Cref{alg:dt,alg:belief} summarize offline training with Adam (\cref{tab:config}). Checkpoints are selected by closed-loop validation RCR; simulator rollouts do not update parameters.

\begin{algorithm}[!htbp]
\caption{Decision Transformer baseline (offline)}
\label{alg:dt}
\begin{algorithmic}[1]
\State \textbf{Input:} dataset $\mathcal{D}$, context length $K$, parameters $\theta, \psi$
\For{each epoch}
  \For{each minibatch $\subset \mathcal{D}$}
    \State Sample windows $\tau_t$ with action targets $\{a_i\}_{i=t-K+1}^{t}$
    \State Encode each observation position $i$ in $\tau_t$ to obtain $h_i$; predict $\hat a_i=\pi_\psi(h_i)$
    \State Update $\theta, \psi$ by minimizing the masked minibatch squared-error loss in \cref{eq:loss-action}
  \EndFor
\EndFor
\State \textbf{Output:} trained parameters $\theta, \psi$
\end{algorithmic}
\end{algorithm}

\begin{algorithm}[!htbp]
\caption{Belief-aware sequence model (offline)}
\label{alg:belief}
\begin{algorithmic}[1]
\State \textbf{Input:} dataset $\mathcal{D}$, context length $K$, belief weight $\lambda_b$, parameters $\theta,
\phi, \psi$
\State \textbf{Initialize:} encoder $f_\theta$, belief head $g_\phi$, action head $\pi_\psi$
\For{each epoch}
  \For{each minibatch $\subset \mathcal{D}$}
    \State Sample windows $\tau_t$ with targets $\{a_i,b_i^\star\}_{i=t-K+1}^{t}$
    \State Encode each observation position $i$ in $\tau_t$ to obtain $h_i$
    \State Predict beliefs $\hat b_i=g_\phi(h_i)$ for $i=t-K+1,\ldots,t$
    \State Predict $\hat a_i$ using the variant-specific action input in \cref{tab:variants}
    \State Compute the masked action and belief squared-error losses using \cref{eq:loss-action,eq:loss-belief}
    \State $\mathcal{L} = \mathcal{L}_{\mathrm{action}} + \lambda_b \mathcal{L}_{\mathrm{belief}}$
    \State Update $\theta, \phi, \psi$ by backpropagation
  \EndFor
\EndFor
\State \textbf{Output:} trained $f_\theta$, $g_\phi$, and $\pi_\psi$
\end{algorithmic}
\end{algorithm}

At deployment, parameters remain fixed; only the action head's belief input can be corrected (\cref{sec:online}).

\FloatBarrier
\section{Action-input ablation of the Coupled model}
\label{sec:exp-ablation}

The Coupled model reads both $h_t$ and $\hat b_t$. To assess its dependence on each input, we replace, at test time and in closed
loop, either input by its mean over the training windows ($\bar h$ or $\bar b$), leaving the other input and all weights unchanged
(\cref{tab:ablation}). Replacing $h_t$ by its mean reduces RCR from \AblNone{} to \AblH: steering depends strongly on
the latent state. Replacing $\hat b_t$ by its mean reduces RCR by \AblBCost{} (to \AblB). This asymmetry indicates a stronger dependence on $h_t$ than on the
explicit belief and is consistent with the limited gain from conditioning the action on both inputs.

\begin{table}[pos=!htbp]
\centering
\caption{Input ablation of Coupled model on test wells: one input of action head is replaced by its
mean over training windows (mean $\pm$ standard deviation of RCR over four seeds).}
\label{tab:ablation}
\begin{tabular}{lc}
\toprule
Action-head input & RCR $\uparrow$ \\
\midrule
$(h_t, \hat b_t)$ (as trained) & 0.912 $\pm$ 0.007 \\
$(\bar h, \hat b_t)$ & 0.367 $\pm$ 0.002 \\
$(h_t, \bar b)$ & 0.896 $\pm$ 0.010 \\
\bottomrule
\end{tabular}

\end{table}

\FloatBarrier
\section{Learning the belief without ground truth}
\label{sec:exp-pfbelief}

To test learning without ground-truth belief labels, we retrain the Coupled model using the particle filter's posterior mean as its target, leaving other settings unchanged. These targets have mean error \PFErrData~ft; evaluation still uses ground truth.

The resulting policy outperforms the ground-truth-trained Coupled model and is comparable to Parallel (\cref{tab:decision}), despite slightly less accurate boundary estimates (\cref{tab:belief}). It is the most robust coupled variant under degraded sensing and still benefits from correction, although gains are smaller (\cref{tab:correction}), consistent with its predictions already resembling the filter. Thus, filter-derived targets preserve steering performance and the belief interface without requiring true boundary labels for training.

\FloatBarrier
\section{Making the belief correctable}
\label{sec:exp-remedies}

\Cref{sec:exp-variants,sec:exp-correction} suggest two explanations for the Strict Bottleneck's limited correctability: redundant belief components and an action head unaccustomed to corrected inputs. We test a nonredundant belief $b_t=[d_t^{\mathrm{base}},\text{dip}_t]$, where $d_t^{\mathrm{base}}$ is bit height above the base and $\text{dip}_t$ is the local base angle in degrees. The particle filter supplies both, with mean dip error 1.2$^\circ$. We also test correction-aware training: the action head receives the target belief at a random 25\% of training positions, while the belief loss remains unchanged. Coupled and Strict Bottleneck models are trained with the new belief, with and without correction-aware training, over four seeds and 80 epochs, covering the selected-checkpoint range of 10--70 epochs (\cref{sec:setup}). Evaluation follows the original protocol.

\begin{figure}[pos=!htbp]
\centering
\includegraphics[width=0.9\linewidth]{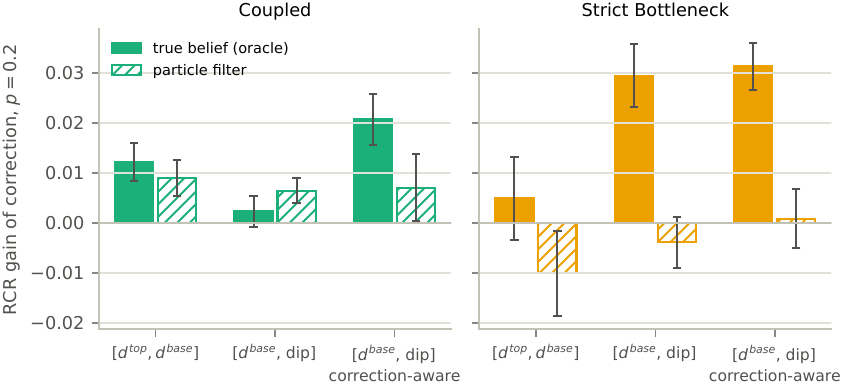}
\caption{Gain in RCR from correcting belief at 20\% of steps on shifted test set, for original belief,
belief $[d^{\mathrm{base}}, \text{dip}]$, and same with correction-aware training. Solid: true belief
(oracle); hatched: particle filter. Bars: mean over four seeds; whiskers: one standard deviation.}
\label{fig:remedies}
\end{figure}

\Cref{tab:remedies} shows similar test-well RCR across variants and improved robustness under degraded sensing with the new representation. Accurate oracle replacement now benefits the bottleneck; correction-aware training further increases oracle gains for both architectures (\cref{fig:remedies}). Particle-filter gains remain much smaller, with no statistically supported improvement for the bottleneck. Its dip estimate is no more accurate than the models' own (1.0--1.6$^\circ$), limiting the benefit of replacement.

The bottleneck's boundary estimates also remain less accurate than the Coupled model's. Removing redundancy therefore does not eliminate the action loss's influence on belief accuracy. It enables useful accurate corrections, while practical gains still depend on estimator quality and the action head's response to replacement.

\begin{table}[pos=!htbp]
\centering
\caption{Two remedies for correctability (Appendix~\ref{sec:exp-remedies}): belief $[d^{\mathrm{base}}, \text{dip}]$ and
correction-aware training, against original Coupled and Strict Bottleneck models. RCR on test wells and
on shifted test set (twice GR-noise variance), belief errors along models' own trajectories on
test wells (ft; 1 ft = 0.3048 m), and gain in RCR when 20\% of steps are corrected with true belief (oracle) or particle filter (PF), paired over wells; $^{*}$: Wilcoxon $p < 0.05$. Mean (and standard deviation) over four seeds.}
\label{tab:remedies}
\small
\begin{tabularx}{\linewidth}{@{}lXcccccc@{}}
\toprule
 & & & \multicolumn{2}{c}{Belief error} & \multicolumn{3}{c}{Shifted sensor} \\
\cmidrule(lr){4-5}\cmidrule(lr){6-8}
Model & Belief & RCR & base (ft) & dip ($^\circ$) & RCR, $p = 0$ & oracle, $p = 0.2$ & PF, $p = 0.2$ \\
\midrule
Coupled & $[d^{top}, d^{base}]$ & 0.912 $\pm$ 0.007 & 1.59 & --- & 0.874 $\pm$ 0.008 & $+0.012$$^{*}$ & $+0.009$$^{*}$ \\
Coupled & $[d^{base}, \text{dip}]$ & 0.913 $\pm$ 0.004 & 1.70 & 1.03 & 0.885 $\pm$ 0.004 & $+0.002$ & $+0.006$$^{*}$ \\
Coupled & $[d^{base}, \text{dip}]$, correction-aware & 0.912 $\pm$ 0.004 & 1.76 & 1.04 & 0.885 $\pm$ 0.009 & $+0.021$$^{*}$ & $+0.007$ \\ \midrule
Strict Bottleneck & $[d^{top}, d^{base}]$ & 0.913 $\pm$ 0.004 & 2.36 & --- & 0.879 $\pm$ 0.009 & $+0.005$ & $-0.010$$^{*}$ \\
Strict Bottleneck & $[d^{base}, \text{dip}]$ & 0.914 $\pm$ 0.010 & 2.54 & 1.62 & 0.884 $\pm$ 0.012 & $+0.029$$^{*}$ & $-0.004$ \\
Strict Bottleneck & $[d^{base}, \text{dip}]$, correction-aware & 0.918 $\pm$ 0.005 & 2.39 & 1.38 & 0.889 $\pm$ 0.002 & $+0.031$$^{*}$ & $+0.001$ \\
\bottomrule
\end{tabularx}

\end{table}

\subsection{Comparison of additional variants with human experts}

The lower part of \cref{tab:experts} reports the additional variants under the same human-comparison protocol. None of their differences from top-quartile players survives Holm correction across ten policies~\citep{holm1979}. These results do not establish superiority; nonsignificant differences in boundary errors likewise do not establish equivalence.

\FloatBarrier
\section*{Acknowledgements}
This work was supported by the project DISTINGUISH (Decision support using neural networks to predict geological
uncertainties when geosteering), funded by Aker BP, Equinor, and the Research Council of Norway (RCN PETROMAKS2
project no.~344236). The APC was funded by the DISTINGUISH project.
The funders had no role in study design, data collection, analysis or interpretation, manuscript preparation, or the decision to submit the article for publication.

\bibliographystyle{cas-model2-names}
\bibliography{refs}

\end{document}